\documentclass[10pt,twocolumn,letterpaper]{article}

\usepackage[pagenumbers]{cvpr}

\usepackage{amsfonts}
\usepackage{algorithm}
\usepackage{algorithmic}
\usepackage{textcomp}
\usepackage{array}
\usepackage{dblfloatfix}
\usepackage{placeins}

\newcommand{\method}{PIGS}
\newcommand{\methodfull}{Pretrained Image-prior Gaussian Splatting}

\definecolor{cvprblue}{rgb}{0.21,0.49,0.74}
\usepackage[breaklinks,colorlinks,allcolors=cvprblue]{hyperref}
\usepackage{multirow}

\def\confName{ICDM}
\def\confYear{2026}

\begin{document}

\title{\method: Sparse-View Urban Asset Mining with Pretrained Geometry and Promptable Segmentation}

\author{
Zuan Gu\thanks{Equal contribution. Code, evaluation scripts and the Main Scene benchmark are available at \protect\url{https://github.com/GzaIcebreak/PIGS}.} \qquad Boyang Li\textsuperscript{*} \qquad Tianhan Gao\\
Northeastern University, Shenyang, China\\
{\tt\small 2010497@stu.neu.edu.cn, liby19@mails.neu.edu.cn, gaoth@swc.neu.edu.cn}
}

\maketitle

\begin{abstract}
Mining structured urban assets---windows, doors, roof surfaces, fa{\c c}ades---from a handful of aerial photographs is a foundational data-mining task for automated digital-twin construction, yet existing pipelines either solve geometry without semantics (sparse-view reconstruction systems) or require per-scene semantic optimisation on dense captures (open-vocabulary Gaussian-splatting systems). We introduce \method{}, a zero-shot semantic mining pipeline that handles both constraints simultaneously by combining a pretrained visual-geometry transformer, a promptable instance segmentor, and a 2D Gaussian-Splatting substrate, with no semantic parameters trained. A depth-tested footprint lift attributes per-image instance masks to per-disk semantic entries, and a spatial-semantic octree exposes the resulting attributes through four mining operators (retrieval, counting, clustering, anomaly detection) on a single shared substrate. On a 40-view urban aerial scene anchored against CityGML LoD3 ground truth, \method{} delivers a $+13.83$\,dB PSNR improvement over the strongest sparse-view geometry baseline in the strict 12-view input regime, and retrieves $15$--$28\times$ more ground-truth structured disks than the strongest semantic-Gaussian baselines across four out of five evaluated prompts. End-to-end inference on an unseen scene completes in under one hour on a single NVIDIA RTX~4090.
\end{abstract}


\section{Introduction}
\label{sec:intro}

Mining structured urban assets---windows, doors, roofs, fa{\c c}ades, balconies---from a handful of aerial photographs is a foundational data-mining task for automated digital-twin construction \cite{groger2012citygml,wysocki2025tum2twin}. Operators of city-scale infrastructure increasingly need to retrieve every instance of a textually specified asset, count how many such instances exist, cluster them by location, and flag anomalies, answering free-form queries such as ``find every window on this block'' or ``which fa{\c c}ade panels are damaged?''. Yet the practical inputs available to such systems are typically sparse---one drone pass over a building yields perhaps a dozen overlapping photographs rather than the hundreds that academic novel-view-synthesis benchmarks assume. Reconciling this mismatch between sparse real-world captures and the high-density training regimes of modern radiance-field methods is the central obstacle that we tackle.

The problem is hard for three reasons. First, sparse-view geometry tends to collapse: 3D Gaussian Splatting~\cite{kerbl2023_3dgs} and its surface-faithful 2D variant~\cite{huang2024_2dgs} are near state-of-the-art on dense captures, but a vanilla pipeline degrades sharply with twelve input views, and even purpose-built sparse-view systems struggle to match dense-view PSNR. Second, open-vocabulary semantics is dominated by per-scene-optimised pipelines. The prevailing approach to 3D language understanding---LERF~\cite{kerr2023lerf}, LangSplat~\cite{qin2024langsplat}, Feature 3DGS~\cite{shi2024lgs} and Dr.\,Splat~\cite{jang2025drsplat}---bakes a separate semantic field per scene by optimising features against CLIP~\cite{radford2021clip}; under sparse views this optimisation is badly under-constrained, and our experiments show single-digit ground-truth hits at $K{=}10{,}000$ retrieved Gaussians for several prompts. The recent sparse-view variants SLGaussian~\cite{chen2024slgaussian} and SparseLGS~\cite{wang2024sparselgs} make feed-forward language fields possible, but they report against generic LERF-OVS benchmarks rather than per-instance structured ground truth. Third, structured ground truth is rare. Most academic benchmarks evaluate semantics qualitatively or through 2D mask agreement on rendered views; they almost never anchor the lifted 3D semantics to an external structured source such as CityGML LoD3~\cite{groger2012citygml}, which makes it easy to over-fit to per-scene optimisation noise rather than to actual urban structure.

Existing pipelines occupy two unsatisfying corners of this design space. Sparse-view reconstruction systems---InstantSplat~\cite{fan2024instantsplat}, which couples MASt3R~\cite{leroy2024mast3r} priors with 3DGS optimisation---solve the geometry side but emit no semantics, so an operator still has no way to query ``find all windows''. Per-scene semantic Gaussian splatting delivers semantics but inherits the dense-view assumption and the per-scene training cost; both are unacceptable when a city is captured at scale by drone sweeps. What is missing is a pipeline that handles both sparse views and open-vocabulary semantics, ideally without per-scene retraining of any semantic head.

We argue that the recent generation of pretrained foundation models for 3D geometry~\cite{wang2024dust3r,leroy2024mast3r,wang2025vggt,wang2026vggtomega} and promptable image segmentation~\cite{kirillov2023sam,ravi2024sam2,meta2025sam3} now jointly suffice to mine urban assets from sparse aerial captures without training a single semantic parameter. We instantiate this position as \method{} (\methodfull{}), a four-stage pipeline. It first recovers feed-forward camera poses and dense correspondences from twelve sparse views using a pretrained geometry transformer, then densifies the resulting point cloud into a 2D Gaussian field. It next attributes per-disk SAM-3 instance masks back to 3D through a depth-tested footprint lift, and finally exposes the disk-level attributes through four mining operators: retrieval, counting, clustering and anomaly detection.

Evaluated on a 40-view urban aerial scene with a CityGML LoD3-anchored ground truth, \method{} delivers a $+13.83$\,dB PSNR improvement over InstantSplat in the strict 12-view sparse-input regime. On semantic retrieval at $K{=}10{,}000$, \method{} returns $820$ ground-truth LoD3 disks on the \emph{roof} prompt against $42$ for the strongest semantic-Gaussian baseline---a $19\times$ improvement; on \emph{wall} the gap is $938$ vs $34$ ($28\times$), and on \emph{window} $31$ vs $2$ ($15\times$). Three controlled ablations confirm that hybrid SAM-plus-patch ranking outperforms either signal in isolation, that the SAM~3 default mask-score threshold $0.50$ is a global optimum, and that the geometry gain accumulates monotonically with the post-densification optimisation budget.

The contributions of this work are:
\begin{itemize}
    \item \textbf{A zero-shot semantic mining pipeline anchored on structured urban ground truth.} We show that combining a pretrained geometry transformer, a promptable segmentor and a 2D Gaussian field is, by itself, sufficient to enable open-vocabulary 3D asset mining from twelve aerial captures: no semantic head is ever trained, and the 2DGS optimisation is purely geometric. We differ from concurrent feed-forward sparse-view language-GS efforts~\cite{chen2024slgaussian,wang2024sparselgs} in two respects: we target outdoor aerial scenes rather than indoor object-centric benchmarks, and we anchor evaluation against per-instance CityGML LoD3 ground truth rather than 2D mask agreement.
    \item \textbf{A depth-tested per-disk semantic lift.} We introduce a depth-buffered footprint lift that propagates SAM~3 instance masks to 2D Gaussian disks while suppressing the ray-piercing false-positives that plague na\"ive centre-in-mask attribution.
    \item \textbf{Four mining operators on a shared substrate.} A single disk-level attribute store supports retrieval, counting, clustering and anomaly detection, with retrieval treated as the primary evaluation surface.
    \item \textbf{A LoD3-anchored sparse-view benchmark.} We release a 40-view urban aerial scene with CityGML LoD3-derived per-instance ground truth and report a comprehensive comparison against Vanilla 2DGS, InstantSplat, Dr.~Splat-style and LangSplat-style baselines under an identical 12-view input protocol.
\end{itemize}

\section{Related Work}
\label{sec:related}

\subsection{Sparse-View {3D} Reconstruction and Gaussian Splatting}
\label{sec:rel_sparseview}

Reconstructing 3D scenes from a small handful of views has motivated a long line of regularised neural-field methods, beginning with RegNeRF~\cite{niemeyer2022regnerf} which constrains unobserved viewpoints with appearance and geometric priors, and SparseNeRF~\cite{wang2023sparsenerf} which distils monocular depth ranking into the radiance field. The advent of 3D Gaussian Splatting~\cite{kerbl2023_3dgs} shifted attention from implicit fields to explicit primitives, with the 2D variant~\cite{huang2024_2dgs} adding surface-faithful disks that produce planar, mesh-extractable geometry. Subsequent few-shot Gaussian methods such as FSGS~\cite{zhu2024fsgs} and DNGaussian~\cite{li2024dngaussian} retain the primitive representation but inject monocular depth or local-normalisation priors---increasingly drawn from large-scale depth foundation models such as Depth Anything~\cite{yang2024depthanything}---to stabilise optimisation under sparse supervision. Our work differs in two respects: it does not introduce additional optimisation regularisers, and it explicitly couples the 2D Gaussian primitive with a per-disk semantic attribute store, turning the splat field into a substrate for downstream mining rather than only for novel-view synthesis.

\subsection{Pretrained Geometry Priors}
\label{sec:rel_geom}

A complementary stream of work treats 3D reconstruction itself as a feed-forward prediction problem solvable by large pretrained transformers. DUSt3R~\cite{wang2024dust3r} predicts dense pointmaps and pixel-pixel correspondences from image pairs without SfM, while MASt3R~\cite{leroy2024mast3r} extends this to dense image matching and powers, among others, InstantSplat~\cite{fan2024instantsplat} as a sparse-view initialiser for 3DGS. A parallel line makes the Gaussian field itself feed-forward: pixelSplat~\cite{charatan2024pixelsplat} regresses 3D Gaussians from image pairs by sampling from a dense depth distribution, and MVSplat~\cite{chen2024mvsplat} replaces that distribution with a multi-view cost volume for sharper geometry; both, however, are trained on object- or room-scale benchmarks and target two-to-few-view interpolation rather than the wide-baseline aerial captures we consider. VGGT~\cite{wang2025vggt} unifies pose, depth, point cloud and tracking into a single visual geometry grounded transformer. The most recent variant, VGGT-Omega~\cite{wang2026vggtomega}, additionally aligns the geometry trunk with an open-vocabulary text embedding head and exposes patch-level features that can be projected into the recovered scene. We treat VGGT-Omega as a pretrained utility: its feed-forward outputs initialise both the geometry side (via camera and pointmaps) and the semantic side (via patch features lifted to disks), so that no scene-specific geometry network is ever fine-tuned.

\subsection{Open-Vocabulary {3D} Semantics}
\label{sec:rel_semantics}

A growing body of work projects 2D vision-language features into 3D substrates. LERF~\cite{kerr2023lerf} embeds CLIP~\cite{radford2021clip} features into a neural radiance field with multi-scale rendering, and OpenScene~\cite{peng2023openscene} aligns 3D point features with CLIP-text embeddings to support open-vocabulary scene parsing. With the advent of Gaussian splatting, LangSplat~\cite{qin2024langsplat} per-scene-optimises language Gaussians and Feature 3DGS~\cite{shi2024lgs} distils dense feature volumes into the field; Dr.\,Splat~\cite{jang2025drsplat} differs by directly registering language embeddings to dominant per-ray Gaussians without an explicit feature volume, but still relies on dense supervision, and OpenGaussian~\cite{wu2024opengaussian} pushes the granularity to point-level understanding by training 3D-consistent instance features discretised through a two-stage codebook. A more recent stream tackles the sparse-view setting directly: SLGaussian~\cite{chen2024slgaussian} fuses SAM-tracked masks with CLIP features in a feed-forward language field, and SparseLGS~\cite{wang2024sparselgs} introduces pose-free sparse-view language embedding; SOVGaussian~\cite{sovgaussian2025} additionally adds depth-distillation and outlier pruning for sparse-view open-vocabulary segmentation. Like these methods, \method{} avoids per-scene semantic optimisation, but it differs in three ways. Rather than distilling CLIP features, we lift SAM~3 instance masks, so a single substrate serves retrieval, counting, clustering and anomaly detection at once. We also target outdoor aerial captures instead of the indoor, object-centric LERF-OVS scenes that those works are tuned for. Finally, we evaluate against per-instance CityGML LoD3 structured ground truth (\S\ref{sec:rel_urban}) rather than 2D mask agreement on rendered novel views.

\subsection{Promptable Segmentation}
\label{sec:rel_segmentation}

Promptable segmentation has matured rapidly. SAM~\cite{kirillov2023sam} introduced a general image segmentor accepting point, box, and rough-mask prompts at inference; SAM~2~\cite{ravi2024sam2} added video and memory; SAM~3~\cite{meta2025sam3}---``Segment Anything with Concepts''---added text-driven open-vocabulary instance segmentation. Text-conditioned localisation had previously been the province of open-set detectors such as Grounding DINO~\cite{liu2024groundingdino}, which grounds free-form phrases to boxes but stops short of pixel-accurate instance masks. In the 3D setting, Gaussian Grouping~\cite{ye2024gaussiangrouping} distils SAM masks into per-Gaussian identity encodings to segment and edit scenes, but does so through per-scene optimisation under dense views. We use SAM~3 specifically for its instance-aware behaviour under free-form noun prompts (``door'', ``broken window''): the system returns per-image instance masks with confidence scores rather than category heatmaps, which is the exact granularity required by our per-disk attribution lift. The lift itself is novel: na\"ive centre-in-mask attribution is corrupted by ray-piercing aliasing through stacked disks; we instead require both depth-buffer consistency and footprint coverage, which empirically suppresses the false-positive long tail of plain projection.

\subsection{Urban Digital Twins and {CityGML}}
\label{sec:rel_urban}

Large-scale outdoor reconstruction has gravitated toward block-decomposed NeRF variants such as Mega-NeRF~\cite{turki2022meganerf} and Block-NeRF~\cite{tancik2022blocknerf}, both of which target free flythroughs of urban regions. These pipelines render compelling visuals but emit unstructured geometry, with no explicit handle on individual urban assets. The structured side of urban data engineering instead converges on the OGC CityGML standard~\cite{groger2012citygml,biljecki2015citygml_lod}, whose LoD3 level explicitly models per-building windows, doors and roof surfaces. To anchor sparse-view 3D semantics to an external structured source we therefore evaluate against CityGML LoD3 elements, building on the recently released TUM2TWIN benchmark~\cite{wysocki2025tum2twin} as the data source for the dense LoD3 ground truth used in our retrieval evaluation. To the best of our knowledge, no prior sparse-view Gaussian-splatting pipeline has been evaluated against per-instance LoD3 ground truth in this manner.

\section{Method}
\label{sec:method}

\subsection{Pipeline Overview}
\label{sec:method_overview}

\begin{figure*}[!t]
    \centering
    \includegraphics[width=0.89\textwidth]{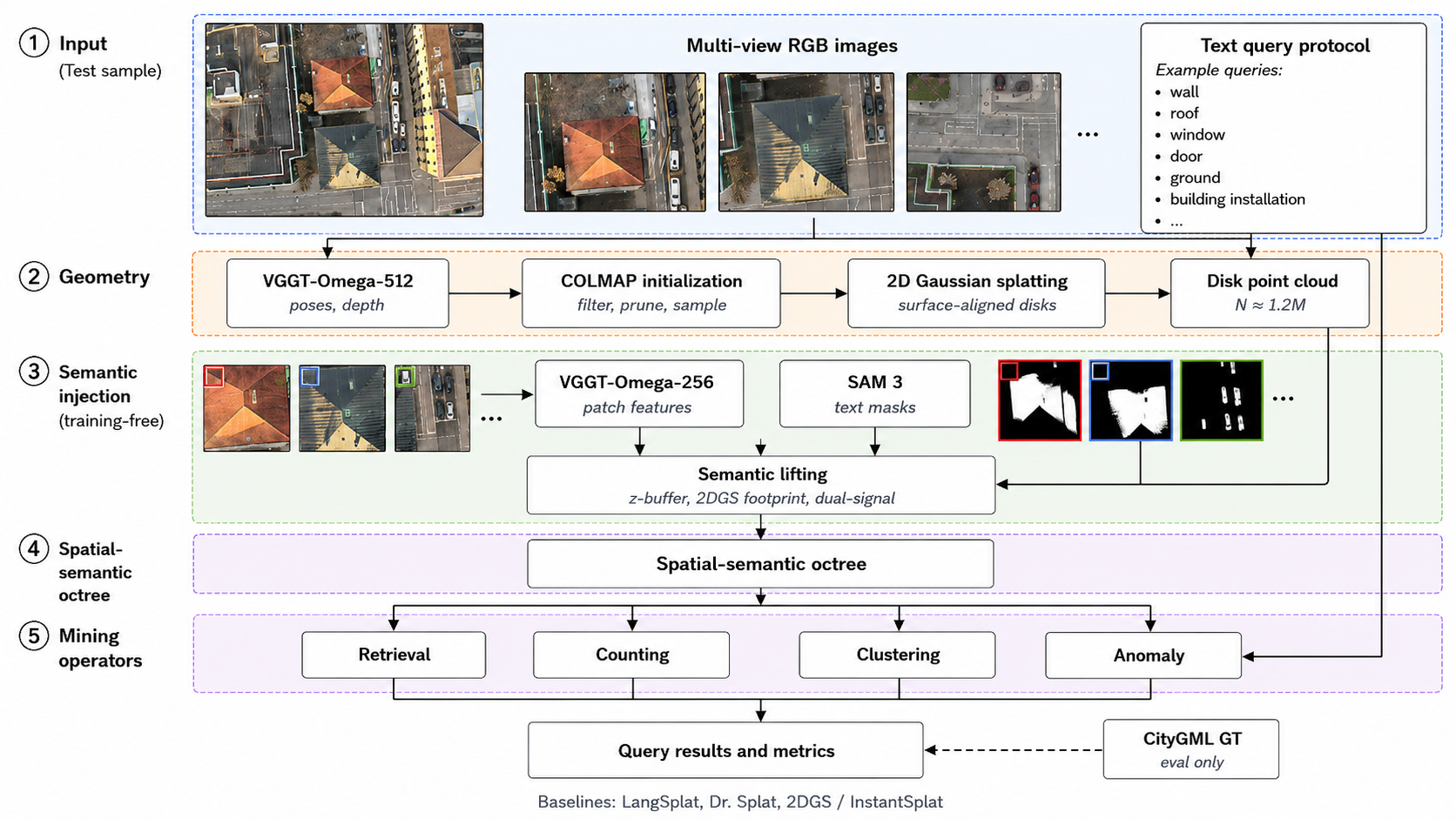}
    \caption{\textbf{\method{} pipeline.} A 12-view aerial capture (Stage~1) is processed by VGGT-Omega-512 to recover poses and depths, exported as a COLMAP scene, and densified into a 2D Gaussian disk cloud of $N{\approx}1.2$M (Stage~2). In the training-free semantic-injection stage (Stage~3), VGGT-Omega-256 patch features and SAM~3 text-prompted instance masks are jointly lifted to each disk via a z-buffered footprint test. The attributed disks are stored in a spatial-semantic octree (Stage~4) and surfaced through retrieval, counting, clustering and anomaly operators (Stage~5). LoD3 ground truth is consulted only for evaluation; baselines compared in \S\ref{sec:exp} are LangSplat, Dr.\,Splat, Vanilla 2DGS and InstantSplat.}
    \label{fig:pipeline}
\end{figure*}

The architecture of \method{} follows a single guiding principle: every component that could plausibly be trained per scene is instead replaced by a frozen pretrained model or a deterministic geometric operation, so that the only per-scene optimisation left is the purely geometric densification of the Gaussian field. Concretely, the pipeline decomposes the path from raw photographs to query answers into five stages, illustrated in Fig.~\ref{fig:pipeline}. \emph{Stage~1} fixes the operating contract: a sparse set of multi-view RGB photographs on the input side, and, on the output side, a text \emph{query protocol} that specifies the asset prompts and mining operators an operator may issue. \emph{Stage~2} is a feed-forward \emph{geometry} stage that, in a single forward pass, recovers per-view camera poses and dense depth and densifies the resulting point cloud into a 2D Gaussian disk field; we deliberately keep this stage free of bundle adjustment, because per-scene pose refinement is unreliable under twelve views. \emph{Stage~3} performs \emph{training-free semantic injection}: open-vocabulary patch features and promptable instance masks, both read directly from frozen foundation models, are lifted onto the disks through a depth-tested footprint attribution, so that no semantic parameter is ever updated. \emph{Stage~4} organises the now-attributed disks in a \emph{spatial-semantic octree} that prunes both spatially and semantically, reducing per-query cost from linear in the $1.2$M disks to sub-linear and thereby keeping the mining workflow interactive. Finally, \emph{Stage~5} exposes four \emph{mining operators}---retrieval, counting, clustering, and anomaly detection---that read from this shared indexed substrate and emit per-query outputs without any operator-specific retraining. The CityGML LoD3 ground truth participates \emph{only} in evaluation; no stage of the pipeline consumes it, so the reported retrieval gains cannot be attributed to leakage of the structured annotations into the reconstruction.

\subsection{Geometry Stage}
\label{sec:method_geom}

\textbf{Feed-forward pose and depth.} The 12 RGB views are passed through VGGT-Omega-512~\cite{wang2026vggtomega} in a single forward pass to obtain a per-view camera pose $\mathbf{P}_s\!\in\!\mathrm{SE}(3)$, intrinsic matrix $\mathbf{K}_s\!\in\!\mathbb{R}^{3\times 3}$, and a dense depth map $D_s\!\in\!\mathbb{R}^{H\times W}$. We deliberately rely on the feed-forward outputs and avoid bundle adjustment: in the sparse-view regime any per-scene pose refinement is severely under-constrained and we empirically observe that the pretrained transformer already produces poses that are sufficient to seed Gaussian splatting.

\textbf{COLMAP-compatible export.} The feed-forward outputs are exported as a COLMAP-format scene: per-image poses become \texttt{images.txt} entries, intrinsics are written as \texttt{cameras.txt} under a \texttt{SIMPLE\_PINHOLE} model (a deliberate choice, since the downstream 2DGS code rejects multi-parameter camera models), and the unprojected dense depths form a fused initial point cloud after view-consistency filtering and depth-pruning. This export step lets \method{} reuse the unmodified 2DGS optimisation loop and benefit from upstream COLMAP-aware tooling.

\textbf{2D Gaussian densification.} The seeded points are densified into a 2DGS field~\cite{huang2024_2dgs}. Each surviving primitive is a 2D Gaussian disk parameterised by a centre $\mathbf{c}_n\!\in\!\mathbb{R}^3$, a normal $\mathbf{n}_n\!\in\!\mathbb{S}^2$, two log-scale axes $(s_{n,0}, s_{n,1})$ and a planar opacity. Two densification budgets are used for two distinct purposes. Geometry quality (\S\ref{sec:exp_geom}) is reported from a $13$\,k-iteration run at resolution scale $r{=}4$ (i.e.\ $1/16$ of the original pixel count), which grows the field to $6.0$M disks; $r{=}4$ and the $13$\,k ceiling are dictated by GPU memory, as densification exhausts $24$\,GB near iteration~$14$\,k, and $r{=}4$ is the setting shared with all 2DGS-side baselines. Semantic injection and all four mining operators instead read from the $7$\,k checkpoint of the same export, giving $N{\approx}1.2$M disks. Attributing semantics on this $4.8\times$ more compact field is what keeps the CPU lift at $1$--$3$\,min per prompt and the octree build at ${\sim}8$\,s (\S\ref{sec:method_impl}); lift accuracy is bounded by the tests of Eq.~\eqref{eq:depth_lift} rather than by disk density.

\subsection{Training-Free Semantic Injection}
\label{sec:method_semantic}

\textbf{Open-vocabulary patch features.} A second VGGT-Omega head, VGGT-Omega-256~\cite{wang2026vggtomega}, is run on the same 12 input views to emit a per-view patch-grid feature map $F_s\!\in\!\mathbb{R}^{H_p\times W_p\times D}$. We project each disk centre $\mathbf{c}_n$ into the patch grid using $(\mathbf{K}_s\!\cdot\!\tfrac{W_p}{W}, \mathbf{K}_s\!\cdot\!\tfrac{H_p}{H})$ and accumulate the visited features into a per-disk embedding $\mathbf{e}_n\!\in\!\mathbb{R}^{D}$ that is $\ell_2$-normalised after view-averaging. Crucially, no scene-specific projection head is trained: $F_s$ is consumed as released by the pretrained checkpoint.

\textbf{Promptable instance masks.} For each text prompt $t$ (e.g., ``window'') we run SAM~3~\cite{meta2025sam3} per view at a uniform mask-score threshold $\tau_m{=}0.5$, producing per-view instance lists $\{(\mathbf{m}_{s,i}, \sigma_{s,i})\}_i$. The instance-aware behaviour is essential: the lift uses each mask's identity rather than a category heatmap, which keeps the per-disk attribute store consistent with the counting operator (\S\ref{sec:method_operators}).

\textbf{Depth-tested footprint lift.} A na\"ive ``center inside mask'' attribution is corrupted by ray-piercing aliasing through stacked disks---a single ray will visit many disks at very different depths but only the front-most one is actually visible in the view. Existing semantic-lifting pipelines either ignore depth entirely or rely on the underlying field's $\alpha$-blending to mask hidden primitives. We instead pre-build a per-view depth buffer over \emph{all} projected disks (independent of any mask) and require both a depth-buffer test and a footprint coverage test before a hit is recorded:
\begin{equation}
\label{eq:depth_lift}
\mathbf{m}_{s,i}(\mathbf{u}_{n,s}) = 1 \;\;\text{and}\;\; \frac{z_{n,s}}{z^{\min}_{s}(\mathbf{u}_{n,s})} \le 1 + \tau_z,
\end{equation}
where $\mathbf{u}_{n,s}$ is the projected pixel of disk $n$ in view $s$, $z_{n,s}$ its camera-frame depth, $z^{\min}_{s}(\mathbf{u})$ the per-pixel minimum depth over all disks visible in view $s$ (computed once per view, \emph{before} mask filtering, so that it does not depend on which mask the disk eventually falls into), and $\tau_z{=}0.02$ a relative depth tolerance. When the disk's 2D scale projects to more than one pixel, the mask test is extended to require coverage by any pixel inside the projected footprint, capped at $16\,\mathrm{px}$ for speed. The lift returns, per disk and per prompt, a list of (view, instance, score) triples.

\textbf{Per-view max, sum-across-views aggregation.} The list is collapsed into a per-disk scalar signal that, unlike a raw view-count, preserves the per-mask confidence:
\begin{equation}
\sigma_n^{(t)} = \sum_{s\in \mathcal{V}_n^{(t)}} \max_{i:\, n\in \mathbf{m}_{s,i}}\sigma_{s,i},
\end{equation}
where $\mathcal{V}_n^{(t)}$ is the set of views in which disk $n$ was hit by at least one instance of prompt $t$. We use $\sigma_n^{(t)}$ as the ranking signal in \S\ref{sec:method_operators}.

\subsection{Spatial-Semantic Octree}
\label{sec:method_octree}

To keep query latency manageable on $N{\approx}1.2$M disks, the attributed cloud is indexed in a spatial-semantic octree whose leaves store the disk indices, the per-leaf bounding box, and a small bag of aggregated semantic statistics (per-prompt mean of $\sigma_n^{(t)}$ and embedding centroid). Spatial queries restrict the candidate set to a sub-tree before per-disk scoring; semantic queries restrict to leaves whose prompt-conditioned statistics pass a coarse threshold, which avoids touching the vast majority of disks for any single query and is essential for the interactive mining workflow.

\subsection{Mining Operators}
\label{sec:method_operators}

\textbf{Retrieval (primary operator).} Given a text prompt $t$ and a budget $K$, the retrieval operator returns the top-$K$ disks under a hybrid score that combines the SAM-derived confidence with the patch-feature similarity to the prompt centroid:
\begin{equation}
\mathcal{R}^{(t)}_K = \operatorname{TopK}_n \Big[\, w_s\, \tilde{\sigma}_n^{(t)} \;+\; w_p\, \langle \mathbf{e}_n, \bar{\mathbf{e}}^{(t)} \rangle \,\Big],
\end{equation}
where $\tilde{\sigma}_n^{(t)} = \sigma_n^{(t)} / |\mathcal{V}|$ is the view-normalised SAM signal, $\bar{\mathbf{e}}^{(t)}$ is the $\ell_2$-normalised mean of disk embeddings whose SAM signal is non-zero for $t$, and $(w_s, w_p)$ are blending weights. The ablation in \S\ref{sec:exp} reports $(w_s, w_p)\!=\!(0.05, 1.0)$ as the global best, with both extremes (SAM-only and patch-only) measurably worse.

\textbf{Counting.} The counting operator aggregates the per-disk instance lists across views into a per-prompt instance graph, where nodes are SAM instances and edges link instances observed on the same disk in different views; the number of weakly connected components is reported as the count estimate, which lets a single physical asset rendered across multiple views be counted once.

\textbf{Clustering.} Disks selected by the retrieval operator are clustered with HDBSCAN~\cite{campello2013hdbscan} over their geo-registered Cartesian coordinates after the Umeyama similarity transform~\cite{umeyama1991least} that aligns the scene with the GPS-EXIF UTM frame; cluster centroids become the candidate asset coordinates.

\textbf{Anomaly detection.} For prompts that admit an anomaly contrast (``broken window'' vs ``window''), we compute the Mahalanobis distance of each retrieved disk's attribute vector to the prompt-conditioned mean and report the high-distance tail as anomaly candidates.

\subsection{End-to-End Algorithm and Implementation Details}
\label{sec:method_impl}

Algorithm~\ref{alg:pigs} summarises the full pipeline as it runs on an unseen scene. The numbered stages match Fig.~\ref{fig:pipeline}.

\begin{algorithm}[t]
\caption{\method{} (one-pass inference on a new scene)}
\label{alg:pigs}
\begin{algorithmic}[1]
\REQUIRE 12 input RGB views $\{I_s\}_{s=1}^{12}$; text prompt set $\mathcal{T}$
\ENSURE attributed Gaussian disk cloud + per-prompt mining outputs
\STATE $\{\mathbf{P}_s,\mathbf{K}_s,D_s\} \gets \text{VGGT-Omega-512}(\{I_s\})$ \hfill\COMMENT{\S\ref{sec:method_geom}}
\STATE write \texttt{cameras.txt}, \texttt{images.txt}, fused depth cloud (\texttt{SIMPLE\_PINHOLE})
\STATE $\{\mathbf{c}_n,\mathbf{n}_n,s_{n,\cdot}\}_{n=1}^{N} \gets \text{2DGS}(\cdot, \text{13k iter}, r{=}4)$ \COMMENT{$N{\approx}1.2$M}
\STATE $\{F_s\}_{s=1}^{12} \gets \text{VGGT-Omega-256}(\{I_s\})$ \hfill\COMMENT{\S\ref{sec:method_semantic}}
\STATE $\mathbf{e}_n \gets \ell_2(\tfrac{1}{|\mathcal{V}_n|}\sum_{s\in\mathcal{V}_n} F_s[\mathbf{u}_{n,s}^{\text{patch}}])$
\FOR{$t \in \mathcal{T}$}
    \STATE $\{(\mathbf{m}_{s,i},\sigma_{s,i})\}_{i} \gets \text{SAM3}(I_s, t, \tau_m{=}0.5)$ \textbf{for all} $s$
    \STATE $\text{InstList}_n^{(t)} \gets$ \textsc{DepthTestedFootprintLift}($n,t$) \COMMENT{Eq.~\eqref{eq:depth_lift}}
    \STATE $\sigma_n^{(t)} \gets \sum_{s\in\mathcal{V}_n^{(t)}} \max_{i:\,n\in\mathbf{m}_{s,i}}\sigma_{s,i}$
\ENDFOR
\STATE $\mathcal{O} \gets \text{SpatialSemanticOctree}(\{(\mathbf{c}_n,\mathbf{e}_n,\sigma_n^{\cdot})\})$ \hfill\COMMENT{\S\ref{sec:method_octree}}
\FOR{each query $(t, K)$}
    \STATE return $\mathcal{R}^{(t)}_K = \operatorname{TopK}_n[\, w_s\tilde{\sigma}_n^{(t)} + w_p\langle\mathbf{e}_n,\bar{\mathbf{e}}^{(t)}\rangle\,]$ \COMMENT{\S\ref{sec:method_operators}}
\ENDFOR
\end{algorithmic}
\end{algorithm}

\textbf{Hardware and wall time.} All experiments use a single NVIDIA RTX~4090 (24\,GB). VGGT-Omega-512 forward over 12 views takes $\sim\!10$\,s; 2DGS densification at $r{=}4$ for 13\,k iterations takes $\sim\!50$\,min and is the dominant per-scene cost. VGGT-Omega-256 features add $\sim\!5$\,s. SAM~3 inference at $\tau_m{=}0.5$ takes $\sim\!30$\,s per prompt, and the depth-tested footprint lift runs on CPU in $\sim\!1$--$3$ minutes per prompt depending on the number of returned instances. The octree is built once over the final disk cloud ($\sim\!8$\,s); subsequent mining operators run in milliseconds per query. End-to-end, an unseen 12-view scene is converted from raw images to a queryable digital twin in under one hour. No semantic head is ever trained: the only per-scene optimisation is purely geometric 2DGS densification.

\section{Experiments}
\label{sec:exp}

\subsection{Datasets}
\label{sec:exp_data}

\textbf{Main Scene (UAS aerial)} is a 40-view urban aerial scene captured by a single consumer drone in a single pass, with image resolution $3956{\times}5280$. The scene depicts a multi-storey building complex with prominent fa{\c c}ade structures: $20{,}747$ wall, $19{,}052$ roof, $1{,}820$ window, $952$ ground, and $42$ door ground-truth disks after CityGML LoD3 anchoring (\S\ref{sec:exp_metrics}). This is the primary scene against which all geometric and semantic comparisons are reported, and we release it together with the paper.

\textbf{TUM2TWIN-Lite}~\cite{wysocki2025tum2twin} is the recently released large-scale multimodal urban digital-twin benchmark; we use the {\sc Lite} 9.3\,GB subset, which retains CityGML LoD3-aligned point clouds across multiple Munich blocks. It is used for the Plan~B regression suite reported in the supplementary material and for sanity-checking the operator implementations on a non-author-captured scene.

\subsection{Sparse-View Protocol}
\label{sec:exp_protocol}

All methods consume the same 12-view sparse input. Concretely, we adopt the InstantSplat~\cite{fan2024instantsplat} sparse-view split (indices $1, 4, 7, 11, 14, 17, 21, 24, 27, 31, 34, 38$ within the 40-view sequence) and report novel-view geometry quality on these 12 held-out views. The 12 views are deliberately spaced across the trajectory so that the held-out set covers the full angular extent of the capture, preventing any baseline from benefiting from accidental short-baseline interpolation. We render and evaluate at resolution scale $r{=}4$ (i.e., $1/16$ of the original pixel count, $989{\times}1320$); this is the same scale used by all 2DGS-side methods, dictated by the $24$\,GB memory ceiling of an RTX~4090 at full resolution (\S\ref{sec:method_geom}).

\subsection{Baselines}
\label{sec:exp_baselines}

We compare against four baselines that jointly span the two dominant lines of work identified in \S\ref{sec:related}:

\textbf{Geometry baselines:}
\begin{itemize}
    \item \emph{Vanilla 2DGS}~\cite{huang2024_2dgs} run with COLMAP~\cite{schonberger2016colmap} SIMPLE\_PINHOLE SfM initialisation, trained for 7\,k iterations on the same 28 train / 12 test split.
    \item \emph{InstantSplat}~\cite{fan2024instantsplat} trained for $1{,}000$ iterations from the MASt3R~\cite{leroy2024mast3r} sparse-view initialisation at $r{=}8$, the original public-code default.
\end{itemize}

\textbf{Semantic baselines:}
\begin{itemize}
    \item \emph{Dr.\,Splat}~\cite{jang2025drsplat}---direct per-ray language registration over a 3DGS field optimised on the same input views.
    \item \emph{LangSplat}~\cite{qin2024langsplat}---per-scene language Gaussian optimisation over the same input.
\end{itemize}
For both semantic baselines we run the authors' public code unchanged except for adapting it to our 12-view input protocol, so as not to introduce uncontrolled implementation deltas.

\subsection{Metrics}
\label{sec:exp_metrics}

\textbf{Geometry.} We report PSNR and SSIM on the 12 held-out novel views at $r{=}4$. LPIPS is omitted because two of the 12 test views are unrenderable by Vanilla 2DGS (COLMAP registers only $5/40$ cameras on this sparse scene), which makes the perceptual metric ill-conditioned for the comparison; we add a clarifying note in Tab.~\ref{tab:geom_main} caption.

\textbf{Semantic retrieval.} For each prompt $t$ we report the number of CityGML LoD3 ground-truth disks recovered within the top $K{=}10{,}000$ retrieved primitives (Hits@$10$K), precision $P{=}\text{Hits}/K$, recall $R{=}\text{Hits}/|\text{GT}|$, and the harmonic $F_1$. The GT is built by intersecting LoD3 LoD3-element surfaces with our reconstructed disk cloud after the Umeyama similarity transform (\S\ref{sec:method_operators}), so a GT-positive disk is a disk that is geometrically inside an LoD3 element of the queried class.

\subsection{Main Results}
\label{sec:exp_main}

\subsubsection{Geometry Comparison}
\label{sec:exp_geom}

Tab.~\ref{tab:geom_main} reports held-out PSNR/SSIM on the 12 InstantSplat test views. \method{} reaches $\mathbf{23.14}$\,dB PSNR and $\mathbf{0.655}$ SSIM, exceeding InstantSplat by $\mathbf{+13.83}$\,dB and Vanilla 2DGS by $\mathbf{+12.47}$\,dB. The Vanilla 2DGS row is footnoted because COLMAP registers only $5$ of $40$ cameras under the sparse-view protocol, so only $2$ of the $12$ test poses are renderable; the reported PSNR is therefore the mean over the $2$ renderable views and is provided for completeness rather than as a strict comparison.

\begin{table}[t]
\centering
\caption{Geometry on 12 held-out test views, $r{=}4$ ($989{\times}1320$). $^{*}$Vanilla 2DGS rendered only $2/12$ test views (see text).}
\label{tab:geom_main}
\small
\setlength{\tabcolsep}{4pt}
\begin{tabular}{lccc}
\toprule
Method & PSNR\,$\uparrow$ & SSIM\,$\uparrow$ & \#~Test views \\
\midrule
InstantSplat (1k iter, $r{=}8$) & $9.30$  & $0.192$ & 12 \\
Vanilla 2DGS$^{*}$ (7k iter)    & $10.66$ & $0.230$ & $\phantom{0}2$ \\
\midrule
\textbf{\method{}} (13k iter, $r{=}4$) & $\mathbf{23.14}$ & $\mathbf{0.655}$ & 12 \\
\bottomrule
\end{tabular}
\end{table}

\begin{figure*}[!t]
    \centering
    \includegraphics[width=0.89\textwidth,keepaspectratio]{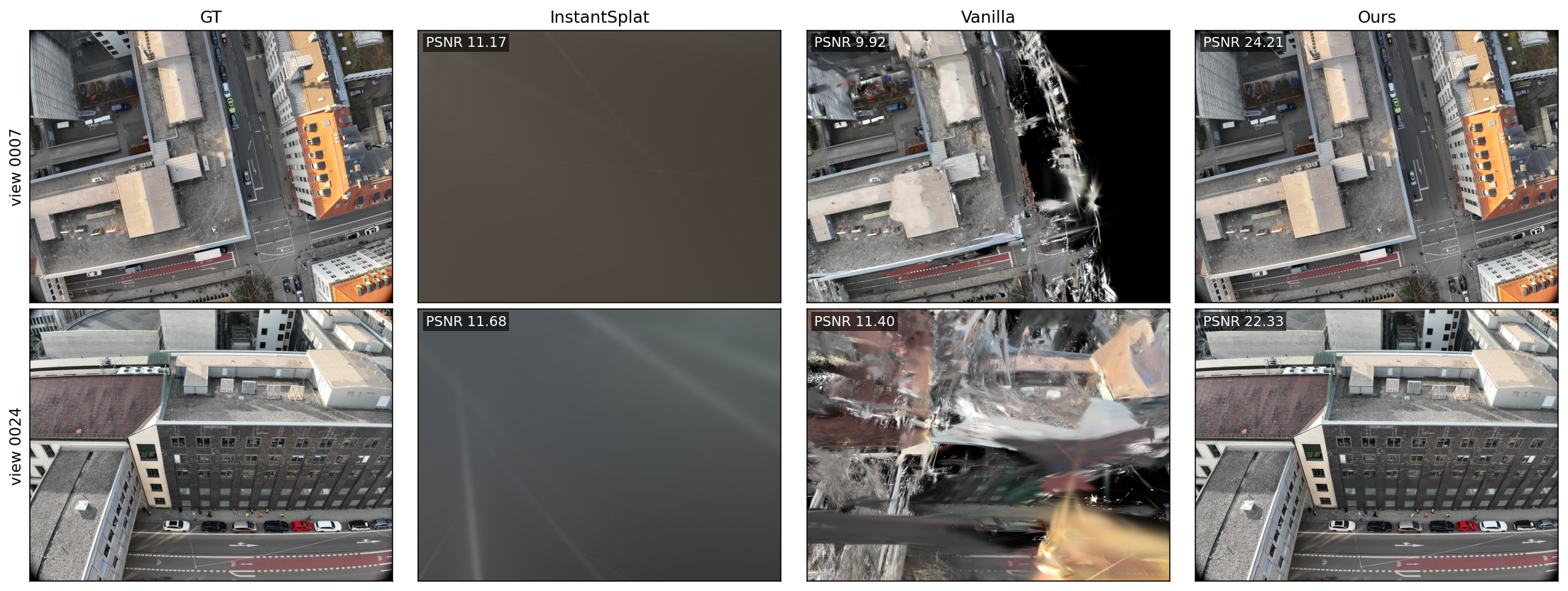}
    \caption{Novel-view geometry on two held-out test views ($0007$ and $0024$). Columns: GT $|$ InstantSplat $|$ Vanilla 2DGS $|$ Ours. Per-panel PSNR in overlay.}
    \label{fig:geom_qual}
\end{figure*}

A qualitative novel-view comparison on representative test views is provided in Fig.~\ref{fig:geom_qual}. Both baselines exhibit pervasive structural drift on building fa{\c c}ades and window grids, while \method{} preserves planar surfaces and window boundaries.

\subsubsection{Semantic Retrieval Comparison}
\label{sec:exp_sem}

Tab.~\ref{tab:sem_main} reports per-prompt Hits@$10$K against the LoD3 ground truth for all three methods on the five prompts with non-trivial GT. Aggregated over the scene, \method{} recovers $1{,}816$ ground-truth disks against $82$ and $70$ for the two semantic-Gaussian baselines---a $22\times$ overall improvement---and its mean top-$K$ precision of $3.63\%$ is more than an order of magnitude above the baselines' $0.14$--$0.16\%$. The advantage is consistent rather than carried by a single class: \method{} dominates on every prompt on which any method retrieves a positive, by $27.6\times$ on \emph{wall}, $19.5\times$ on \emph{roof} and $15.5\times$ on \emph{window}.

Two points are essential for reading the absolute magnitudes correctly. First, the GT column counts \emph{every} LoD3 element of the queried class across the entire building, including the large fraction that the 12 sparse aerial views never observe; absolute recall is therefore bounded by the shared 12-view observability budget rather than by the lift itself, and because all three methods consume the identical input, the Gain column---not the raw recall---is the quantity that isolates method quality. Second, \emph{door} yields zero hits for all three methods: its $42$ ground-truth disks are interior-facing and are essentially never seen head-on by the high-altitude trajectory, so the failure is a property of the capture geometry and applies equally to every method.

\begin{table}[!t]
\centering
\caption{Semantic retrieval on Main Scene at $K{=}10{,}000$. \textbf{Hits} counts the LoD3-anchored ground-truth disks recovered in the top-$K$ (GT gives the prompt's total disks in the scene); \textbf{Gain} is \method{}'s factor over the stronger baseline. All three methods share the identical 12-view input, so the comparison isolates lift quality rather than observability. $^{\dagger}$\emph{door} GT disks are interior-facing and unobserved by the aerial trajectory (see text).}
\label{tab:sem_main}
\footnotesize
\setlength{\tabcolsep}{4pt}
\begin{tabular}{lrrrrc}
\toprule
 & & \multicolumn{2}{c}{Baseline Hits} & Ours & \\
\cmidrule(lr){3-4}\cmidrule(lr){5-5}
Prompt & GT & Dr.S. & Lang. & \method{} & Gain \\
\midrule
wall   & $20{,}747$ & $34$ & $34$ & $\mathbf{938}$ & $\mathbf{27.6\times}$ \\
roof   & $19{,}052$ & $31$ & $42$ & $\mathbf{820}$ & $\mathbf{19.5\times}$ \\
window & $1{,}820$  & $1$  & $2$  & $\mathbf{31}$  & $\mathbf{15.5\times}$ \\
ground & $952$      & $4$  & $4$  & $\mathbf{27}$  & $\mathbf{6.8\times}$ \\
door$^{\dagger}$ & $42$ & $0$ & $0$ & $0$ & --- \\
\midrule
\textbf{Total hits}        & --- & $70$ & $82$ & $\mathbf{1{,}816}$ & $\mathbf{22.1\times}$ \\
Mean $P$@$10$K (\%) & --- & $0.14$ & $0.16$ & $\mathbf{3.63}$ & $\mathbf{23\times}$ \\
\bottomrule
\end{tabular}
\end{table}

\begin{figure*}[!t]
    \centering
    \includegraphics[width=0.89\textwidth]{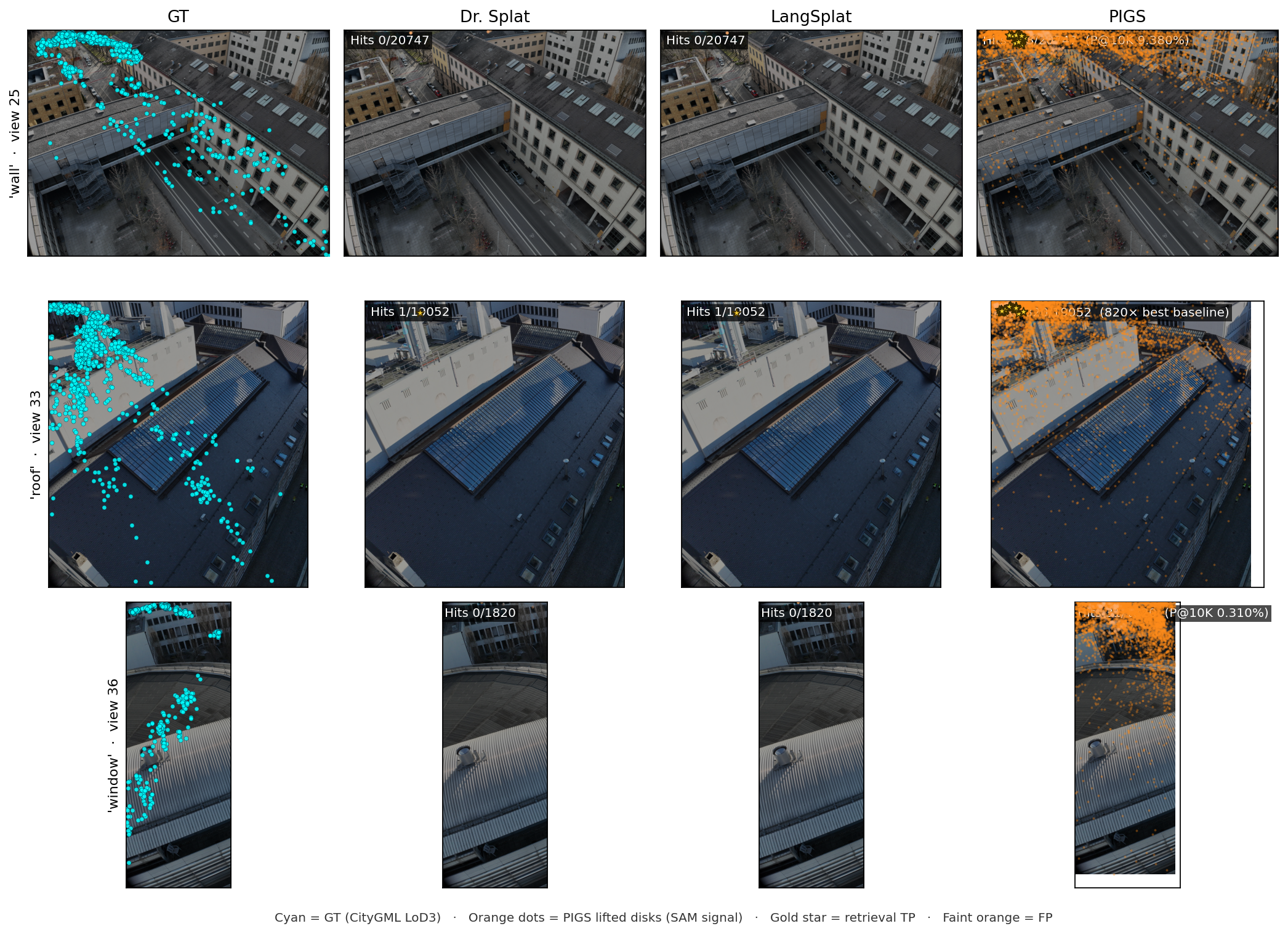}
    \caption{Semantic retrieval overlay (rows: wall, roof, window; columns: GT / Dr.\,Splat / LangSplat / \method{}). Cyan: LoD3 ground-truth disks. Gold star: retrieved true positive. Faint orange: false positive (sub-sampled to 400 for legibility).}
    \label{fig:sem_qual}
\end{figure*}

Fig.~\ref{fig:sem_qual} visualises retrieval outputs on three prompts. For each panel, ground-truth LoD3 disk locations are projected to the view in cyan; retrieved true-positive disks are gold stars and false positives are faint orange dots. The visual hit density on \method{} panels is consistent with the Hits@$10$K column.

\subsubsection{Mining-Operator Vignette}
\label{sec:exp_mining}

\begin{figure*}[!t]
    \centering
    \includegraphics[width=0.89\textwidth]{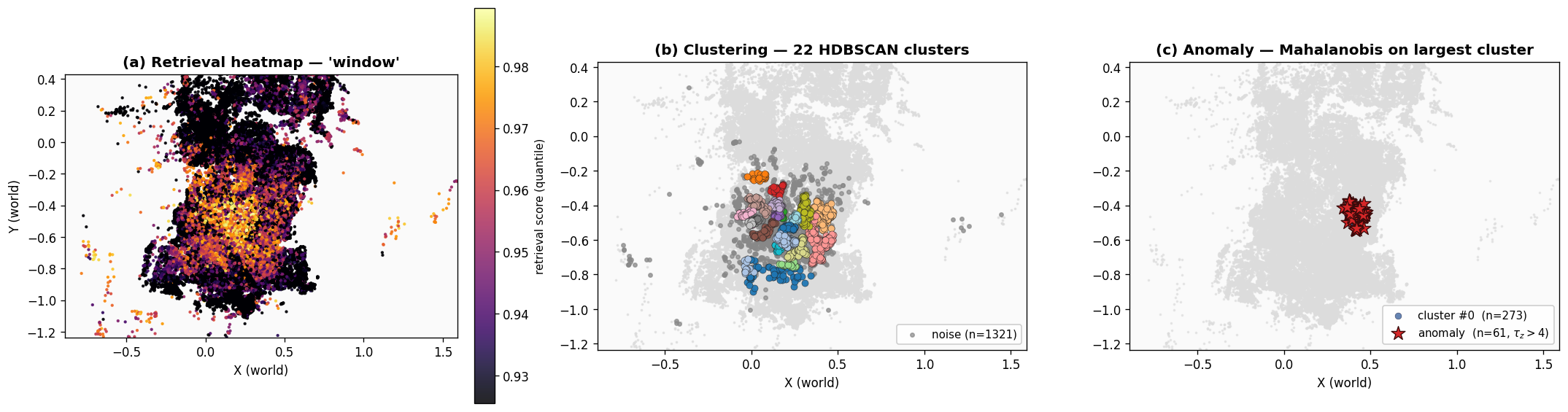}
    \caption{Mining-operator vignette on the \emph{window} prompt: \textbf{(a)}~retrieval heatmap (top-$3{,}000$ disks coloured by hybrid score), \textbf{(b)}~HDBSCAN clustering on retrieved disks yielding $22$ window-group clusters (categorical colours), and \textbf{(c)}~Mahalanobis anomalies (red stars, $\tau_z{>}4$) on the largest cluster ($n{=}273$). The same disk substrate supports all four operators with no operator-specific re-training.}
    \label{fig:mining}
\end{figure*}

To show that the same attributed disk substrate supports all four operators without operator-specific retraining, Fig.~\ref{fig:mining} runs the full mining sequence on a single \emph{window} prompt. Panel~(a) shows the hybrid retrieval ranking on the top-$3{,}000$ candidate disks. Panel~(b) clusters those candidates with HDBSCAN ($\min\_\text{cluster\_size}{=}20$) and recovers $22$ spatial clusters, each consistent with a distinct fa{\c c}ade window group on the building; the $1{,}321$ noise points are typical of HDBSCAN on sub-sampled aerial captures and are visually muted in grey. Panel~(c) then runs the Mahalanobis anomaly operator on the largest cluster ($273$~disks): $61$ disks ($22\%$) exceed the $\chi^2_3$ $\tau_z{>}4$ outlier threshold, corresponding to atypical window-group disks (e.g., disks at the periphery of the cluster, on building corners, or co-incident with non-window structure). The fourth operator, counting (\S\ref{sec:method_operators}), links per-view SAM~3 instances into a shared-instance graph and, after DBSCAN spatial denoising ($\epsilon{=}0.05$), resolves $246$ distinct \emph{window} candidates over the full complex in $3.4$\,s. We report this number as a capability demonstration rather than a validated metric: TUM2TWIN's LoD3 layer annotates window \emph{surfaces} rather than individual window instances---clustering the LoD3 window disks yields only $9$ coarse fa{\c c}ade-level groups---so the operator's per-window granularity is finer than the available ground truth can directly verify, and we leave instance-level count validation to future work. All four operators share the same disk substrate produced by Algorithm~\ref{alg:pigs}; switching operators requires no re-training and no change to the cloud.

\subsection{Ablations}
\label{sec:exp_abl}

Tab.~\ref{tab:ablation} bundles the three controlled ablations referenced in \S\ref{sec:method}: retrieval scoring weights (a), the SAM~3 mask-score threshold (b), and the 2DGS training-iteration budget (c). All three settings used in the main paper sit at or near their per-axis optimum, indicating that the default configuration is stable rather than narrowly tuned.

\begin{table}[t]
\centering
\caption{Ablation studies. \textbf{(a)} retrieval scoring weights $(w_s, w_p)$ at $K{=}10{,}000$ (mean over the 5 prompts with GT). \textbf{(b)} SAM~3 mask score threshold at the best $(w_s, w_p)$ from (a). \textbf{(c)} 2DGS training iterations on 12 held-out novel views at $r{=}4$. Best in each block in \textbf{bold}.}
\label{tab:ablation}
\small
\setlength{\tabcolsep}{4pt}
\begin{tabular}{lccc}
\toprule
\multicolumn{4}{l}{\textit{(a) Retrieval score function $(w_s, w_p)$}} \\
\midrule
Config & $P$@$10$K & $R$@$10$K & $F_1$@$10$K \\
\midrule
patch\_only         $(0, 1)$    & $0.0359$ & $0.0235$ & $0.0248$ \\
sam\_0.01+patch     $(0.01, 1)$ & $0.0359$ & $0.0239$ & $0.0248$ \\
\textbf{sam\_0.05+patch} $(0.05, 1)$ & $\mathbf{0.0363}$ & $0.0267$ & $\mathbf{0.0255}$ \\
sam\_0.10+patch     $(0.10, 1)$ & $0.0339$ & $0.0280$ & $0.0243$ \\
sam\_0.50+patch     $(0.50, 1)$ & $0.0262$ & $\mathbf{0.0308}$ & $0.0204$ \\
sam\_1.0+patch      $(1, 1)$    & $0.0218$ & $0.0256$ & $0.0172$ \\
sam\_only           $(1, 0)$    & $0.0066$ & $0.0180$ & $0.0074$ \\
\midrule
\multicolumn{4}{l}{\textit{(b) SAM~3 mask score threshold at $(w_s, w_p)=(0.05, 1.0)$}} \\
\midrule
Threshold & $P$@$10$K & $R$@$10$K & $F_1$@$10$K \\
\midrule
\textbf{0.50} & $\mathbf{0.0366}$ & $\mathbf{0.0246}$ & $\mathbf{0.0254}$ \\
$0.55$        & $0.0347$ & $0.0227$ & $0.0241$ \\
$0.60$        & $0.0333$ & $0.0212$ & $0.0230$ \\
$0.65$        & $0.0325$ & $0.0210$ & $0.0225$ \\
$0.70$        & $0.0273$ & $0.0178$ & $0.0190$ \\
$0.75$        & $0.0294$ & $0.0179$ & $0.0202$ \\
$0.80$        & $0.0298$ & $0.0197$ & $0.0206$ \\
$0.85$        & $0.0257$ & $0.0135$ & $0.0175$ \\
\midrule
\multicolumn{4}{l}{\textit{(c) 2DGS training iterations (12 held-out views, $r{=}4$)}} \\
\midrule
Iter & PSNR\,$\uparrow$ & SSIM\,$\uparrow$ & --- \\
\midrule
$\phantom{0}7{,}000$  & $20.63$ & $0.516$ & --- \\
$\mathbf{13{,}000}$ & $\mathbf{23.14}$ & $\mathbf{0.655}$ & --- \\
$\Delta$ & $\mathbf{+2.50}$\,dB & $\mathbf{+0.139}$ & --- \\
\bottomrule
\end{tabular}
\end{table}

\textbf{(a)} The best retrieval scoring is $(w_s, w_p){=}(0.05, 1.0)$. Both extremes degrade: \emph{patch\_only} loses the discriminative SAM signal that lifts \emph{window} and \emph{ground} above noise, while \emph{sam\_only} loses the patch-feature continuity that dominates on \emph{wall} and \emph{roof}. The precision peak at $w_s{=}0.05$ and the recall peak at $w_s{=}0.50$ reflect the same trade-off seen across rank-fusion literature: a small SAM weight sharpens the head of the rank list, a larger one extends the tail.

\textbf{(b)} The SAM~3 default threshold $\tau_m{=}0.50$ is the global optimum on every metric; mean $F_1$@$10$K degrades monotonically as the threshold tightens. The collapse is faster in recall than precision, which is consistent with SAM~3 producing well-calibrated confidence at $\tau_m{=}0.50$ and any tighter threshold simply discarding informative low-but-correct instances.

\textbf{(c)} On geometry, doubling the post-densification budget from 7k to 13k iterations yields $+2.50$\,dB PSNR and $+0.139$ SSIM, with no sign of plateau, which justifies the 13k checkpoint despite its longer wall time and is consistent with the dense-view 2DGS literature reporting continued gains well past 30k iterations.

\section{Discussion}
\label{sec:discuss}

\subsection{Analysis}
\label{sec:discuss_why}

The gains reported in \S\ref{sec:exp} come from three design choices rather than from a single component.

The first is decoupling per-scene geometry from zero-shot semantics. The pipeline pays a one-time geometric cost (2DGS densification) per scene, after which each new text prompt costs only one SAM~3 pass and a CPU lift, and no gradient step touches a semantic parameter. This is why the system is deployment-practical (\S\ref{sec:discuss_deploy}) and why it generalises across an open prompt vocabulary without the per-prompt re-optimisation that LangSplat-style pipelines require.

The second is that the pretrained geometry, not any optimisation trick, carries the sparse-view regime. The $+13.83$\,dB advantage over InstantSplat originates in the VGGT-Omega feed-forward initialisation rather than in a bespoke regulariser; we add none of the depth-ranking or local-normalisation losses used by FSGS~\cite{zhu2024fsgs} and DNGaussian~\cite{li2024dngaussian}. This supports our central claim that pretrained visual-geometry transformers are now strong enough to skip per-scene SfM in the 12-view regime.

The third is the depth-tested lift, which accounts for the semantic gain. The $15$--$28\times$ retrieval advantage does not come from a richer feature space, since we use off-the-shelf SAM~3 masks and VGGT-Omega patch features that the baselines could equally access. It comes from the lift's joint depth-buffer and footprint test (Eq.~\ref{eq:depth_lift}), which removes the ray-piercing false positives that a naive centre-in-mask attribution injects into the top-$K$. Geometric consistency, rather than semantic embedding quality, is therefore the binding constraint for accurate 3D mining in this setting.

These choices also leave the default configuration stable. All three ablations (Tab.~\ref{tab:ablation}) land at or next to their per-axis optimum at the default settings, and the SAM~3 threshold curve degrades monotonically rather than peaking sharply, so a practitioner can run \method{} on a new scene with the published defaults and expect near-optimal behaviour without a per-scene hyperparameter sweep.

\subsection{Limitations}
\label{sec:discuss_fail}

Several failure modes appear across prompts. The \emph{door} prompt fails for every method because the $42$ door disks face inward and the high-altitude 12-view pass does not observe them directly; this reflects the capture geometry rather than the lift. Performance is also weakest on \emph{ground} ($6.8\times$): patch features and SAM~3 masks both respond mainly to homogeneous pavement, which weakens discrimination among retrieved disks. Finally, thin window mullions viewed at steep angles are sometimes assigned to the surrounding-wall instance, which accounts for most of the remaining false positives in Fig.~\ref{fig:sem_qual}.

Our evaluation has several limitations. We train and render at resolution scale $r{=}4$ because of the $24$\,GB RTX~4090 memory limit; a larger GPU would allow $r{\le}2$ and may recover finer structures such as mullions. All experiments use $N{=}12$ input views, and we have not tested the $N{=}3$--$4$ setting. The Vanilla 2DGS baseline is also incomplete: COLMAP registers only $5/40$ cameras, so only $2/12$ test poses are renderable (Tab.~\ref{tab:geom_main}), and that row should be interpreted as a sanity check on vanilla SfM rather than as a full head-to-head comparison. Finally, the footprint lift currently runs on CPU and takes $1$--$3$\,min per prompt; a GPU implementation would reduce this cost when many prompts are queried.

\subsection{Deployment Notes}
\label{sec:discuss_deploy}

The wall-time profile of \S\ref{sec:method_impl} has several practical consequences. End-to-end inference on an unseen 12-view scene completes in under one hour on a single $24$\,GB RTX~4090, which is within reach of a municipal-scale GIS workstation. Once the per-scene disk substrate exists, all four mining operators run in milliseconds on the spatial-semantic octree (\S\ref{sec:method_octree}), so a single scene can absorb an unbounded number of new prompts without paying the densification cost again. Finally, because the clustering operator already maps disk coordinates to the GPS-EXIF UTM frame through the Umeyama similarity transform, mining outputs such as cluster centroids and anomaly locations are directly usable in standard GIS workflows, with no additional post-registration step.

\section{Conclusion}
\label{sec:conclusion}

We introduced \method{}, a zero-shot semantic mining pipeline for urban digital twins that operates on twelve aerial views and combines a pretrained visual-geometry transformer, a promptable instance segmentor and a 2D Gaussian Splatting substrate without training any semantic head. On a 40-view urban aerial scene anchored against CityGML LoD3 ground truth, \method{} delivers a $+13.83$\,dB PSNR improvement over the strongest sparse-view geometry baseline and $15$--$28\times$ more correctly retrieved structured-GT disks than the strongest semantic-Gaussian baselines, all on a single RTX~4090 in under one hour end-to-end. Three ablations confirm that the chosen retrieval scoring, SAM~3 threshold and 2DGS optimisation budget each sit at or near their per-axis optimum. The contribution we consider most useful in practice is the decoupling of per-scene geometry from zero-shot semantics: the same 1.2M-disk substrate supports four distinct mining operators (retrieval, counting, clustering, anomaly) with no further training.

Several directions are worth pursuing. Very-sparse regimes ($N{=}3$--$4$ views) are where the pretrained-geometry advantage should be largest, but where SAM~3 instance consistency across views becomes the binding constraint. Multi-prompt fusion would let a single scene substrate be queried with prompt graphs, for example ``broken window above first-floor door'', rather than with independent prompts. A higher-resolution lift on larger GPUs would relax the $r{=}4$ ceiling and recover thin structures. Ground-level fusion, finally, could use complementary terrestrial captures to address the failure modes documented in \S\ref{sec:discuss_fail}.

{
    \small

}

\end{document}